\PassOptionsToPackage{table}{xcolor}
\documentclass[10pt, logo, copyright]{nv}

\usepackage{booktabs} 
\usepackage{caption}  
\usepackage{pifont}

\usepackage{amssymb}
\usepackage{subcaption}
\usepackage[table]{xcolor}
\usepackage{xcolor}   
\usepackage{multirow}
\usepackage{tabularx}
\usepackage{makecell} 
\usepackage{url}
\usepackage{booktabs}
\usepackage{graphicx}
\usepackage{animate}
\usepackage{afterpage}
\usepackage{xspace}
\usepackage{amsmath,amsfonts,bm}
\AtBeginDocument{%
  \setlength{\abovedisplayskip}{2pt}%
  \setlength{\belowdisplayskip}{2pt}%
  \setlength{\abovedisplayshortskip}{0pt}%
  \setlength{\belowdisplayshortskip}{2pt}%
}
\usepackage{enumitem}
\usepackage{cite}
\usepackage[ruled]{algorithm2e}

\usepackage{cleveref}
\crefname{section}{Sec.}{Secs.}
\crefname{table}{Tab.}{Tabs.}
\crefname{figure}{Fig.}{Figs.}
\crefname{algorithm}{Alg.}{Algs.}

\definecolor{cvprblue}{rgb}{0.21,0.49,0.74}
\definecolor{iccvblue}{rgb}{0.21,0.49,0.74}
\definecolor{mitblue}{rgb}{0.88,0.95,0.96}
\definecolor{gold}{rgb}{0.75,0.6,0.12}
\colorlet{shadecolor}{gray!40}
\definecolor{mydarkred}{rgb}{0.8,0.02,0.02}

\newcolumntype{g}{>{\columncolor{mitblue}}c}
\newcolumntype{f}{>{\columncolor{mitblue}}l}
\newcolumntype{h}{>{\columncolor{mitblue}}r}
\newcolumntype{i}{>{\columncolor{gray}}c}

\newcommand{\cmark}{\ding{51}}%
\newcommand{\xmark}{\ding{55}}%

\newcommand{\eg}{\textit{e.g.,}\xspace}

\newcommand{\myPara}[1]{\noindent\textbf{#1}}

\usepackage[most]{tcolorbox}

\DeclareCaptionFont{paperfigure}{\normalfont\rmfamily\fontsize{10}{12}\selectfont\microtypesetup{expansion=false}}
\ExplSyntaxOn
\NewDocumentCommand{\visualmethodfont}{m}{
  \fontfamily{phv}\bfseries
  \fontsize{\fp_eval:n{7 * #1 / \dim_to_fp:n{\linewidth}}bp}
           {\fp_eval:n{8 * #1 / \dim_to_fp:n{\linewidth}}bp}\selectfont
}
\NewDocumentCommand{\visualsubcaptionfont}{m}{
  \normalfont\rmfamily
  \fontsize{\fp_eval:n{10 * #1 / \dim_to_fp:n{\linewidth}}bp}
           {\fp_eval:n{12 * #1 / \dim_to_fp:n{\linewidth}}bp}\selectfont
  \microtypesetup{expansion=false}
}
\ExplSyntaxOff

\title{
  AnyFlow 2.0: Large-Scale Video Diffusion Distillation with Distributional Trajectory Regression}

\author{
  {\fontsize{8.5}{11}\selectfont Yuchao Gu$^{\dagger}$, Guian Fang$^{\dagger}$, Yiren Song$^{\dagger}$, Junyi Wu$^{\dagger}$, Lan Chen$^{\dagger}$, Jingyu Xin$^{\dagger}$}, \\
  {\fontsize{8.5}{11}\selectfont\bfseries Yuxin Jiang, Guanqi Zhan, Liming Lu, Junyu Chen, Wenhang Ge, Qi Mao} \\\vspace{2pt}
  {\fontsize{8.5}{11}\selectfont\bfseries Yixuan Ye, Dongyue Lu, Junchao Huang, Mike Zheng Shou, Song Han, Han Cai$^{*}$} \\~\\
  NVIDIA \\\vspace{4pt}
  \url{https://nvlabs.github.io/AnyFlow/2.0}
}
\correspondingauthor{Han Cai (hcai@nvidia.com)}

\begin{abstract}
  Joint trajectory and distribution distillation aims to preserve teacher dynamics and diversity while correcting distributional drift in few-step diffusion models. However, prior joint distillation methods such as AnyFlow still suffer from diversity loss. We attribute this to insufficient guidance within large transitions and the application of trajectory and distribution supervision to different states. To address these limitations, we introduce \textbf{\textit{AnyFlow 2.0}}, a single-stage diffusion distillation framework trained with \textbf{\textit{distributional trajectory regression (DTR)}}.
  The key idea of DTR is that trajectory and distribution supervision complement each other when applied to the same on-policy student states. Specifically, we continuously parameterize the student's output trajectory within each large transition and jointly apply trajectory and distribution supervision to the same intermediate states along this trajectory. By narrowing the gap between student and teacher state distributions, DTR enables more accurate teacher velocity feedback and yields more stable generation than pure velocity regression. We further introduce a parameterized fake score to mitigate distribution mixing in standard fake-score estimation, providing more accurate distributional supervision.
  Experiments demonstrate the benefits of joint supervision in AnyFlow 2.0, which outperforms pure trajectory-based and distribution-based methods as well as prior joint distillation baselines, achieving state-of-the-art data-free distillation across text-to-image, text-to-video, and omnimodal diffusion models ranging from 5.6B to 33B parameters. When extended to autoregressive video diffusion post-training, AnyFlow 2.0 demonstrates superior trajectory initialization in video world models and streaming generative rendering.

\end{abstract}

\begin{document}
\maketitle

\afterpage{
\begin{figure}[!t]
  \centering
  \includegraphics[width=\linewidth]{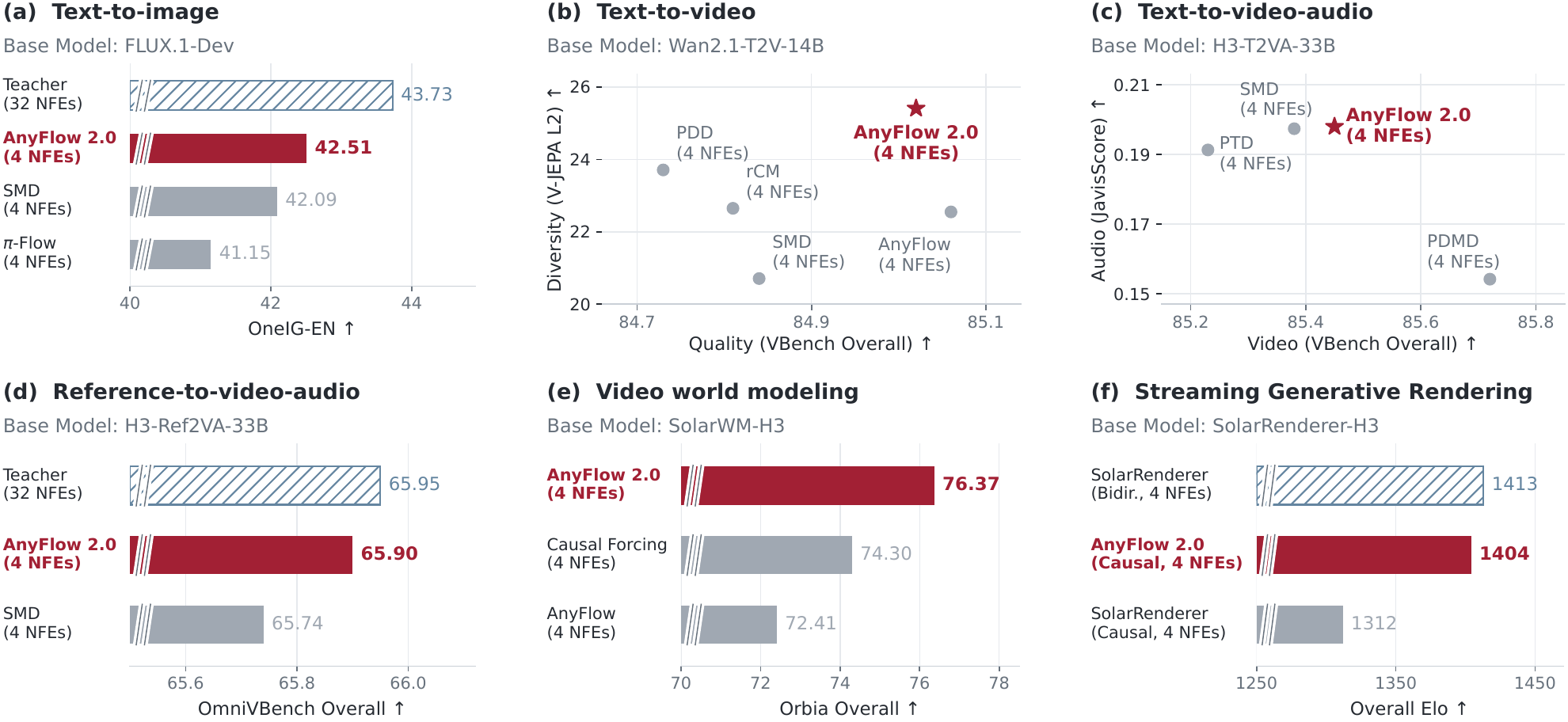}
  \caption{\textbf{Quantitative Performance of AnyFlow 2.0 for Diffusion Distillation.}
  AnyFlow 2.0 achieves superior performance in both data-free bidirectional
  diffusion distillation (a--d) and autoregressive video diffusion post-training (e, f).}
  \label{fig:multitask_overview}
\end{figure}

}

\section{Introduction}
\label{sec:intro}

Flow matching~\cite{lipman2023flow,liu2023rectified} has emerged as a scalable
pretraining paradigm for large-scale image, video, and omni diffusion models,
but requires post-training distillation to reduce sampling cost.
Trajectory-based distillation methods~\cite{lu2024simplifying,geng2025mean,kim2024consistency,song2023consistency,boffi2024flow}
seek to imitate teacher dynamics,
progressing from endpoint mappings in consistency distillation (\eg
sCM~\cite{lu2024simplifying} and rCM~\cite{zheng2025large}) to transitions
between arbitrary times in flow map distillation (\eg
MeanFlow~\cite{geng2025mean} and AnyFlow~\cite{gu2026anyflow}).
More recently, on-policy velocity regression (\eg
$\pi$-Flow~\cite{chen2025piflow} and PDD~\cite{shaul2026parallel}) directly
supervises intermediate dynamics by querying teacher velocities along student
trajectories.
However, the limited capacity of few-step students makes it difficult to fully
reproduce teacher trajectories, leading to compromised visual quality.
In parallel, distribution-based distillation (\eg DMD~\cite{yin2024one} and
DMD2~\cite{yin2024improved}) relaxes trajectory constraints by aligning student
and teacher marginal distributions, achieving better visual quality but suffering
from mode collapse and reduced sample diversity~\cite{chen2025piflow,zheng2025large,shaul2026parallel}.

These limitations motivate joint trajectory and distribution distillation~\cite{yin2024one,zheng2025large,gu2026anyflow,wu2026diversity}, aiming to
improve generation quality through distributional correction while preserving
teacher dynamics and sample diversity through trajectory supervision.
An early attempt, DMD~\cite{yin2024one}, combines distribution matching with
regression to fixed teacher-generated samples.
Later methods, including rCM~\cite{zheng2025large} and
AnyFlow~\cite{gu2026anyflow}, combine distribution matching with consistency and
flow-map objectives, respectively.
Yet jointly optimizing these objectives does not necessarily realize their
complementary benefits.
For example, AnyFlow~\cite{gu2026anyflow} still exhibits substantial diversity loss, retaining the
mode-seeking behavior of distribution matching.
We argue that AnyFlow lacks fine-grained and aligned supervision, as
its trajectory objectives primarily constrain transition endpoints on
teacher-derived states, while distribution matching acts on student rollouts.

To address these limitations, we introduce \textbf{AnyFlow 2.0}, a single-stage diffusion
distillation framework trained with
\textbf{\emph{distributional trajectory regression (DTR)}}.
The key idea of DTR is that trajectory and distribution supervision complement
each other when applied to the same on-policy student states.
Specifically, we parameterize the student with a continuous curvature head that
decodes intermediate states and velocities along its trajectory from a single
backbone evaluation.
At each position along the student's predicted trajectory, velocity regression
supervises the predicted velocity to preserve teacher dynamics, while
distribution matching supervises the state distribution to correct
distributional errors, enabling complementary distillation in a single training
stage.
Compared with pure velocity regression, DTR reduces the gap between the
student's and teacher's intermediate state distributions under few backbone
evaluations, enabling more reliable teacher feedback and more stable visual results.
Compared with pure distribution matching, DTR anchors distributional correction
to the target ODE trajectory,
yielding finer visual details and mitigating mode collapse.

Although DTR offers complementary benefits, we find that standard fake-score
estimation in DMD is not well suited to supervising intermediate states in
flow-matching models. The main challenges are extrapolation errors and
distribution mixing. Standard fake-score estimation in DMD extrapolates
intermediate student states to the clean endpoint using predicted velocities,
without accounting for corrections from later student steps. Full-range
re-noising can propagate these extrapolation errors into distributional
supervision. Moreover, extrapolations from different student steps and query
times are mixed without distinguishing their sources. To address these two
issues, we introduce a \textbf{\emph{parameterized fake score}} conditioned on the source
extrapolation range to distinguish these distributions, and restrict score
estimation to the local noise range of the enclosing student step. With this
design, we obtain more accurate distributional supervision and further improve
the performance of DTR.

Our contributions are summarized as follows:
\begin{itemize}
    \item We propose AnyFlow 2.0, a single-stage diffusion
    distillation framework trained with
    \emph{distributional trajectory regression (DTR)}. DTR applies
    fine-grained trajectory and distribution supervision at the same on-policy
    student states through a continuous curvature head.
    \item To achieve more accurate distributional supervision, we introduce a
    \emph{parameterized fake score} that mitigates extrapolation errors and distribution
    mixing observed in standard fake-score estimation.
    \item AnyFlow 2.0 achieves superior performance in both data-free bidirectional
    diffusion distillation and autoregressive video diffusion post-training, as demonstrated
    in Figure~\ref{fig:multitask_overview}.
\end{itemize}

\section{Related Work}
\label{sec:related_work}

\subsection{Trajectory-Based Distillation}

Trajectory-based distillation accelerates sampling by learning a few-step
approximation of teacher denoising trajectories.
Early consistency distillation methods~\cite{song2023consistency,lu2024simplifying,luo2023latent,zheng2025large}
map states along the same probability-flow ODE trajectory to a shared clean
endpoint. However, this endpoint supervision provides limited constraints on
the student's intermediate trajectory.
Segment-wise consistency methods~\cite{heek2024multistep,wang2024phased,ren2024hyper}
extend supervision to local endpoints within predefined time intervals,
incorporating more teacher trajectory information.
Flow map methods~\cite{kim2024consistency,boffi2024flow,geng2025mean,gu2026anyflow,sabour2025align}
further generalize these mappings to arbitrary time pairs.
Within this formulation, Lagrangian distillation~\cite{boffi2024flow}
matches student trajectory derivatives to teacher velocities at the same
states, providing fine-grained guidance within large student transitions.
Building on this principle, $\pi$-Flow~\cite{chen2025piflow} and
PDD~\cite{shaul2026parallel} develop efficient on-policy velocity regression
through a lightweight velocity policy and parallel subinterval predictions,
respectively. More recently, SMD~\cite{zhang2026simplifying} and
PTD~\cite{feng2026parametric} model within-step velocity variations using a
training-only residual proxy and endpoint-preserving polynomial curves,
respectively.

However, velocity regression constrains student state distributions only
implicitly through teacher velocity fitting~\cite{boffi2024flow}.
While exact fitting would align the induced distributions~\cite{boffi2024flow},
the capacity bottleneck of few-step students makes such fitting
difficult~\cite{feng2026parametric}.
To address this, AnyFlow 2.0 jointly optimizes state distributions
and velocity predictions at the same on-policy student states, explicitly
correcting distributional errors under few-step capacity constraints.

\subsection{Distribution-Based Distillation}

Distribution-based distillation~\cite{wang2023prolificdreamer,luo2023diffinstruct,yin2024one,yin2024improved,sauer2024adversarial,lin2024sdxllightning,lin2025apt,lin2025aapt,lu2025adversarial,yu2026dmad,liu2026cdm,fan2026phaseddmd,luo2025trajectory}
aims to accelerate generation by aligning a
few-step student's output distribution with that of a pretrained teacher.
DMD~\cite{yin2024one} formulates a distribution-matching objective based on
teacher--student score differences, together with paired regression to stabilize
training. DMD2~\cite{yin2024improved} removes the paired regression requirement to relax
constraints imposed by fixed teacher sampling paths, while improving fake-score
tracking.
Extending distribution matching beyond the final output,
TDM~\cite{luo2025trajectory} matches student and teacher distributions across
diffusion timesteps to support few-step deterministic sampling.
Subsequent work improves training stability and scalability through better
distribution estimation~\cite{ge2026senseflow}, decoupled
optimization~\cite{liu2025decoupled}, and more reliable matching
gradients~\cite{wang2026pdmd}.

Although distribution matching produces high-quality samples, its mode-seeking
behavior can reduce sample diversity and lead to mode
collapse~\cite{chen2025piflow,zheng2025large,shaul2026parallel}.
AnyFlow 2.0 mitigates this limitation by jointly applying distribution matching
and velocity regression at the same on-policy student states, anchoring
distributional correction to the target ODE trajectory to better preserve sample diversity.

\subsection{Joint Trajectory and Distribution Distillation}

Joint trajectory and distribution distillation~\cite{yin2024one,yin2024improved,zheng2025large,gu2026anyflow,shaul2026parallel,huang2025selfforcing,zhu2026causalforcing,li2026distillalign,sun2026swiftvideo,liu2026crossdistill,wu2026diversity} aims to improve generation
quality while preserving sample diversity by combining trajectory supervision
with distribution matching. This direction can be roughly divided into joint
training and trajectory initialization followed by distribution refinement.
For joint training, DMD~\cite{yin2024one} initially combines distribution matching with paired
regression to fixed teacher-generated samples.
DMD2~\cite{yin2024improved} removes this regression to avoid costly teacher
sampling and relax constraints imposed by fixed teacher paths.
Later, rCM~\cite{zheng2025large} and AnyFlow~\cite{gu2026anyflow} combine
trajectory supervision on data interpolants with distribution matching on
student rollouts through consistency and flow-map objectives.
However, these hybrid designs can still suffer from mode collapse and reduced
sample diversity~\cite{shaul2026parallel}.
For trajectory initialization followed by distribution refinement, methods such
as Self-Forcing~\cite{huang2025selfforcing} and Causal Forcing~\cite{zhu2026causalforcing}
use ODE distillation to initialize a few-step student before DMD refinement.
Yet initialization alone does not prevent subsequent mode-seeking optimization
from reducing coverage and diversity~\cite{li2026distillalign}.

AnyFlow 2.0 falls within the joint-training paradigm. Unlike
DMD~\cite{yin2024one}, rCM~\cite{zheng2025large}, and AnyFlow~\cite{gu2026anyflow},
it applies velocity regression and distribution matching at the same intermediate
states along the student's own fine-grained trajectory, enabling the two
objectives to complement each other.

\subsection{Autoregressive Video Diffusion Post-Training}

Current autoregressive video diffusion post-training commonly follows the
Self-Forcing~\cite{huang2025selfforcing,yin2025causvid} paradigm, initializing a few-step causal
student before addressing exposure bias through asymmetric DMD with a
bidirectional teacher.
Later methods, including AnyFlow~\cite{gu2026anyflow}, Causal
Forcing~\cite{zhu2026causalforcing}, and Causal rCM~\cite{zheng2026causalrcm},
explore improved autoregressive trajectory initialization through flow-map and
consistency formulations.
This paradigm has been applied to streaming video
generation~\cite{yang2025longlive,liu2025rollingforcing,shin2026motionstream},
interactive video world modeling~\cite{he2026matrixgame2,sun2026worldplay,huang2026solarwm},
and streaming generative rendering~\cite{fang2026solarrenderer,lu2026streamrenderh3,huang2026edenlive}.
Following this line, we demonstrate that AnyFlow 2.0 provides a stronger
trajectory initialization for autoregressive video diffusion post-training across diverse
applications.

\begin{figure*}[!tb]
    \centering
    \includegraphics[width=\linewidth]{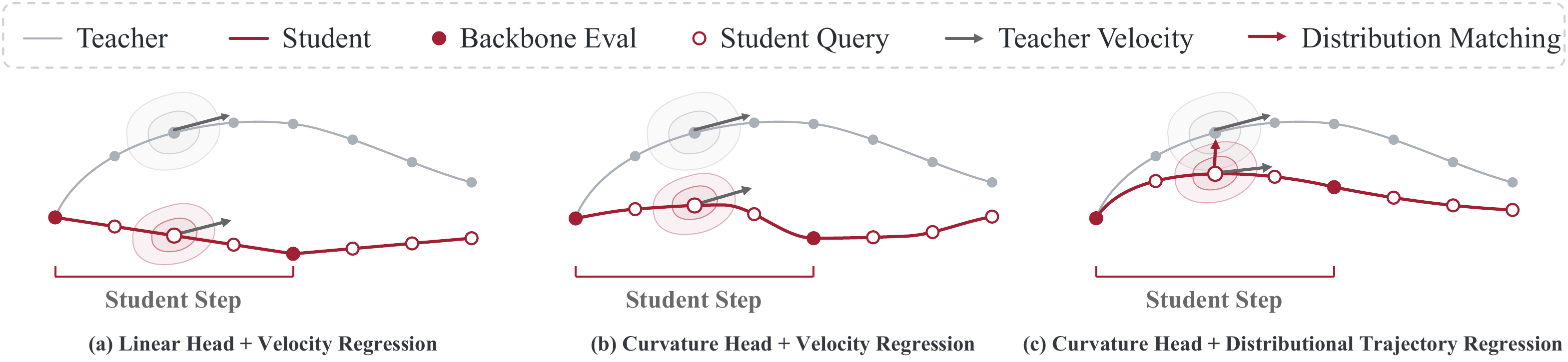}
    \caption{\textbf{Overview of AnyFlow 2.0 Paradigm.}
    Compared with the on-policy velocity regression baseline in (a), the curvature
    head in (b) parameterizes each student step as a continuous trajectory,
    enabling intermediate states and velocities to be decoded from a single
    backbone evaluation. At each query within a student step, (c) DTR jointly
    matches student state distributions to teacher distributions and regresses
    predicted velocities to teacher velocities evaluated at the same states.}
    \label{fig:pipeline}
\end{figure*}

\begin{table*}[!tb]
\centering
\resizebox{\linewidth}{!}{%
\begin{tabular}{l c c|c|c|c c|c c c}
\toprule
\multirow{2}{*}{\makecell{\textbf{Head}\\\textbf{Type}}} & \multirow{2}{*}{\textbf{NFEs}} & \multirow{2}{*}{\makecell{\textbf{Training}\\\textbf{Objective}}}
& \multirow{2}{*}{\makecell{\textbf{MMD$^2$ $\downarrow$}\\\textbf{($\times10^{-2}$)}}}
& \multirow{2}{*}{\makecell{\textbf{VBench}\\\textbf{Overall $\uparrow$}}}
& \multicolumn{2}{c|}{\textbf{Audio Quality}}
& \multicolumn{3}{c}{\textbf{Audio-Video Alignment}} \\
\cmidrule(lr){6-7}\cmidrule(lr){8-10}
& & & & & \textbf{Aesthetics $\uparrow$} & \textbf{IB-TA $\uparrow$}
& \textbf{IB-AV $\uparrow$} & \textbf{DeSync $\downarrow$} & \textbf{JavisScore $\uparrow$} \\
\midrule
Linear & 16 & VR & -0.74 & 85.03 & 3.530 & 0.142 & 0.252 & 0.741 & 0.207 \\
Linear & 8 & VR & 3.01 & 84.92 & 3.520 & 0.141 & 0.250 & 0.758 & 0.203 \\
\midrule
Linear & 4 & VR & 10.46 & 85.38 & 3.447 & 0.135 & 0.242 & 0.759 & 0.197 \\
Linear & 4 & DTR & \textbf{7.81} & \textbf{85.54} & \textbf{3.483} & \textbf{0.149} & \textbf{0.253} & \textbf{0.753} & \textbf{0.204} \\
\midrule
Curvature & 4 & VR & 12.82 & 85.13 & 3.425 & 0.132 & 0.246 & 0.727 & 0.199 \\
\rowcolor{mitblue}Curvature & 4 & DTR & \textbf{7.24} & \textbf{85.72} & \textbf{3.485} & \textbf{0.144} & \textbf{0.251} & \textbf{0.725} & \textbf{0.201} \\
\bottomrule
\end{tabular}%
}
\caption{\textbf{Ablation of Distributional Trajectory Regression on H3-T2VA-33B.}
Under limited backbone evaluations, on-policy velocity regression (VR) alone leaves
a substantial gap between student and teacher state distributions, measured by
MMD$^2$~\cite{gretton2012kernel} between their intermediate-state features. A curvature head alone does
not close this gap, whereas distributional trajectory regression (DTR) reduces
the discrepancy and improves generation quality.}
\label{tab:motivation}
\label{tab:motivation_h3}
\label{tab:training_objective}
\label{tab:dense_tm_ablation}
\end{table*}

\section{Method}
\label{sec:method}

\subsection{AnyFlow 2.0 Motivation}
\label{sec:motivation}

\myPara{Motivation.}
On-policy velocity regression distills teacher dynamics by matching
student-predicted velocities to teacher velocities evaluated along the
student's own trajectory.
\textbf{\textit{Under perfect velocity fitting}}, ODE solution uniqueness ensures that student
trajectories match teacher trajectories from the same initial states, thereby
recovering the teacher's state distributions under a shared initial
distribution~\cite{boffi2024flow}.
However, we question whether few-step students can accurately fit teacher
velocities under limited backbone evaluations. We therefore evaluate velocity
regression on H3-T2VA-33B and report generation quality and intermediate-state
distribution discrepancies in Table~\ref{tab:motivation}.

\myPara{Observation.}
As summarized in Table~\ref{tab:motivation}, reducing the sampling budget from
16 to 4 NFEs increases intermediate-state feature MMD$^2$ from $-0.74$ to
$10.46$, accompanied by consistent degradation across audio
metrics.
However, applying DTR reduces MMD$^2$ from 10.46 to 7.81 and improves all audio
metrics, supporting the benefits of joint trajectory and distribution
distillation. Adding a curvature head further reduces MMD$^2$ to 7.24 and
achieves the highest VBench Overall score of 85.72, whereas the same
modification under velocity regression alone yields no improvement.
Under limited sampling budgets, on-policy velocity regression (VR) cannot meet
the ideal velocity-fitting condition needed to recover intermediate-state
distributions. In contrast, distributional trajectory regression (DTR)
substantially reduces this distributional gap and achieves the best generation
quality.
These observations highlight the potential of joint trajectory and distribution distillation, which we
elaborate on in Sec.~\ref{sec:pipeline}.

\subsection{AnyFlow 2.0 Pipeline}
\label{sec:pipeline}

\myPara{Overview.}
As illustrated in Figure~\ref{fig:pipeline}, AnyFlow 2.0 uses a continuous
curvature head (Sec.~\ref{sec:architecture}) to represent fine-grained student
trajectories and applies distributional trajectory regression
(Sec.~\ref{sec:training_objective}) to jointly supervise states and velocities
along them. To improve the accuracy of this distributional supervision, we
introduce a parameterized fake score with local re-noising
(Sec.~\ref{sec:parameterized_fake_score}).

\begin{figure*}[!t]
    \centering
    \includegraphics[width=\linewidth]{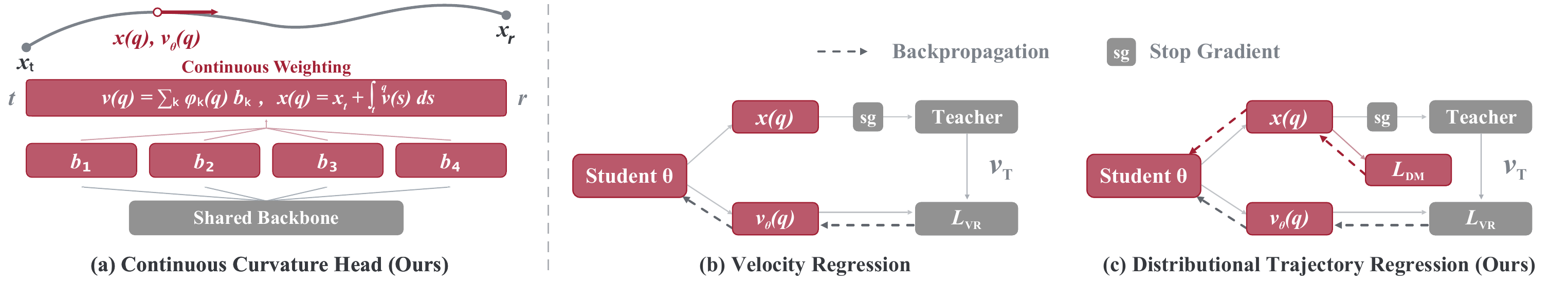}
    \caption{\textbf{Continuous Curvature Head and Distributional Trajectory Regression.}
    (a) The continuous curvature head decodes intermediate states and velocities
    from shared velocity bases. (b) Velocity regression queries teacher velocities
    at detached student states and updates the student through its predicted
    velocities. (c) DTR adds distribution matching at the same student query
    states, directly correcting their distributions while retaining velocity
    regression.}
    \label{fig:curvature_head_and_dtr}
\end{figure*}

\begin{table*}[!tb]
\centering
\resizebox{\linewidth}{!}{%
\setlength{\tabcolsep}{3pt}
\begin{tabular}{l c|c|c|c c c|c c|c c}
\toprule
\multirow{3}{*}{\makecell{\textbf{Trajectory}\\\textbf{Distillation}}}
& \multirow{3}{*}{\makecell{\textbf{Distribution}\\\textbf{Distillation}}}
& \multirow{3}{*}{\makecell{\textbf{Aligned}\\\textbf{State}}}
& \multirow{3}{*}{\makecell{\textbf{Training Cost}\\\textbf{(s/iter) $\downarrow$}}}
& \multicolumn{3}{c|}{\textbf{VBench Score}}
& \multicolumn{4}{c}{\textbf{Diversity Score}} \\
\cmidrule(lr){5-7}\cmidrule(lr){8-11}
& & & & \multirow{2}{*}{\textbf{Quality $\uparrow$}}
& \multirow{2}{*}{\textbf{Semantic $\uparrow$}}
& \multirow{2}{*}{\textbf{Overall $\uparrow$}}
& \multicolumn{2}{c|}{\textbf{V-JEPA 2}}
& \multicolumn{2}{c}{\textbf{VideoMAEv2}} \\
\cmidrule(lr){8-9}\cmidrule(lr){10-11}
& & & & & & & \textbf{Cosine $\uparrow$} & \textbf{L2 $\uparrow$}
& \textbf{Cosine $\uparrow$} & \textbf{L2 $\uparrow$} \\
\midrule
\xmark & \multirow{4}{*}{\cmark} & N/A & \textbf{23.94} & \textbf{85.36} & 80.71 & \textbf{84.43} & 0.0679 & 19.40 & 0.0097 & 2.26 \\
MeanFlow &  & \xmark & 42.40 & 84.62 & \textbf{81.76} & 84.05 & 0.0913 & 22.89 & 0.0154 & 2.85 \\
Teacher Rollout &  & \cmark & 35.27 & 83.97 & 79.51 & 83.08 & 0.1137 & 26.05 & 0.0204 & 3.37 \\
\rowcolor{mitblue}Velocity Regression &  & \cmark & 28.88 & 84.87 & 81.19 & 84.13 & \textbf{0.1231} & \textbf{26.80} & \textbf{0.0229} & \textbf{3.54} \\
\bottomrule
\end{tabular}%
}
\caption{\textbf{Ablation of Trajectory Supervision on Wan-T2V-14B.}
Among various trajectory supervision methods, velocity regression achieves the
lowest training cost while delivering the highest VBench Overall score and
sample diversity.}
\label{tab:dm_design_ablation}
\label{tab:dm_supervision_location}
\label{tab:fake_parameterization}
\end{table*}

\subsubsection{Continuous Curvature Head}
\label{sec:architecture}

Previous methods such as AnyFlow~\cite{gu2026anyflow} and
MeanFlow~\cite{geng2025mean} represent each student step with a single
interval-average velocity. PDD~\cite{shaul2026parallel} extends this design by
predicting average velocities for multiple discrete subintervals in parallel
from one backbone evaluation. Inspired by PDD, we decode the features of a
coarse student step into a more flexible continuous trajectory that captures
within-step velocity variations.

As illustrated in Figure~\ref{fig:curvature_head_and_dtr}(a), a single backbone
evaluation produces features \(h_\theta=F_\theta(x_t,t,r,c)\) for a student
step \(t\to r\), where \(c\) denotes the generation condition. We use
normalized diffusion time, with noise at time one and clean samples at time
zero. The curvature head projects these features into \(K\) velocity bases
\(b_{\theta,k}=H_{\theta,k}(h_\theta)\), which are combined with
continuous time-dependent weights to decode the velocity at any query time
\(q\in[r,t]\):
\par
\begingroup
\vspace{-8pt}
\fontsize{8pt}{10pt}\selectfont
\setlength{\abovedisplayskip}{0pt}
\setlength{\abovedisplayshortskip}{0pt}
\begin{equation}
    v_\theta(q)=\sum_{k=1}^{K}\phi_k(q)b_{\theta,k}.
\label{eq:curvature_velocity}
\end{equation}
\par
\endgroup
\noindent
Here \(\phi_k\) are fixed triangular basis functions with uniformly spaced
centers in a normalized time coordinate. With \(K=1\), the weight is constant
and the representation reduces to a linear student step.

This continuous parameterization provides both intermediate states and their
corresponding predicted velocities along the student path. Pointwise evaluation
gives \(v_\theta(q)\), while integrating the same representation gives
\par
\begingroup
\vspace{-8pt}
\fontsize{8pt}{10pt}\selectfont
\setlength{\abovedisplayskip}{0pt}
\setlength{\abovedisplayshortskip}{0pt}
\begin{equation}
    x_\theta(q)=x_t+(q-t)\sum_{k=1}^{K}\bar\phi_k(t,q)b_{\theta,k},\qquad q<t.
\label{eq:curvature_state}
\end{equation}
\par
\endgroup
\noindent
where \(\bar\phi_k(t,q)=\frac{1}{q-t}\int_t^q\phi_k(s)\,\mathrm ds\).
The decoded state and velocity naturally satisfy the path-integral relation
\(\mathrm d x_\theta(q)/\mathrm dq=v_\theta(q)\), with
\(x_\theta(t)=x_t\); setting \(q=r\) gives the next sampling state.
All queries reuse the same predicted velocity bases without additional backbone
evaluations, providing differentiable states and velocities at shared
supervision locations for DTR in Sec.~\ref{sec:training_objective}.
At inference, the output projections can be fused into a single output head
per interval, preserving the base model's per-step inference cost.

\begin{figure*}[!tb]
    \centering
    \includegraphics[width=\linewidth]{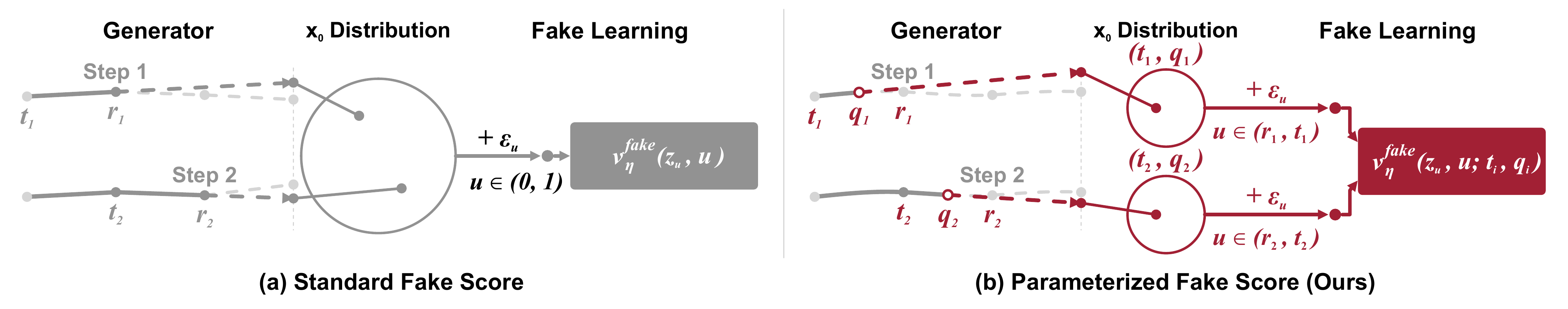}
    \caption{\textbf{Illustration of Parameterized Fake Score.}
    (a) Standard fake-score estimation in DMD2~\cite{yin2024improved}
    mixes re-noised extrapolations from different student steps.
    (b) Parameterized fake score supports distribution matching at intermediate
    queries $q\in(r,t)$ rather than only the endpoint $r$, and uses the curvature
    head to condition score learning on $(t,q)$, distinguishing their re-noised
    distributions.}
    \label{fig:dense_tm_comparison}
\end{figure*}

\begin{table*}[!tb]
\centering
\resizebox{\linewidth}{!}{%
\begin{tabular}{l c|c c c|c c|c c}
\toprule
\multirow{3}{*}{\textbf{Fake Score}}
& \multirow{3}{*}{\makecell{\textbf{Re-noising}\\\textbf{Range}}}
& \multicolumn{3}{c|}{\textbf{VBench Score}}
& \multicolumn{4}{c}{\textbf{Diversity Score}} \\
\cmidrule(lr){3-5}\cmidrule(lr){6-9}
& & \multirow{2}{*}{\textbf{Quality $\uparrow$}}
& \multirow{2}{*}{\textbf{Semantic $\uparrow$}}
& \multirow{2}{*}{\textbf{Overall $\uparrow$}}
& \multicolumn{2}{c|}{\textbf{V-JEPA 2}}
& \multicolumn{2}{c}{\textbf{VideoMAEv2}} \\
\cmidrule(lr){6-7}\cmidrule(lr){8-9}
& & & & & \textbf{Cosine $\uparrow$} & \textbf{L2 $\uparrow$}
& \textbf{Cosine $\uparrow$} & \textbf{L2 $\uparrow$} \\
\midrule
Standard & Full & 84.87 & 81.19 & 84.13 & \textbf{0.1231} & \textbf{26.80} & \textbf{0.0229} & \textbf{3.54} \\
Standard & Local & 85.50 & 81.16 & 84.63 & 0.1209 & 26.46 & 0.0222 & 3.45 \\
\rowcolor{mitblue}Parameterized & Local & \textbf{85.94} & \textbf{81.34} & \textbf{85.02} & 0.1119 & 25.41 & 0.0211 & 3.36 \\
\bottomrule
\end{tabular}}
\caption{\textbf{Ablation of Parameterized Fake Score on Wan-T2V-14B.}
The parameterized fake score and local re-noising improve visual quality and
achieve comparable sample diversity.}
\label{tab:fake_score_comparison}
\end{table*}

\subsubsection{Distributional Trajectory Regression}
\label{sec:training_objective}

\begin{table}[tbp]
\begingroup
\centering
\small
\setlength{\tabcolsep}{2.7pt}
\renewcommand{\arraystretch}{1.0}
\resizebox{\linewidth}{!}{%
\begin{tabular}{@{}lccccc@{}}
\toprule
\textbf{Foundation model}
& \textbf{FLUX.1-Dev-12B}
& \textbf{FLUX.3-Base-5.6B}
& \textbf{Wan2.1-T2V-14B}
& \textbf{H3-T2VA-33B}
& \textbf{H3-Ref2VA-33B}\\
\textbf{Task} & Text-to-Image & Text-to-Image & Text-to-Video
& Text-to-Video-Audio & Reference-to-Video-Audio\\
\midrule
\multicolumn{6}{c}{\textbf{Data Settings}} \\
\midrule
Training data & t2i-prompts-3m~\cite{chen2025piflow} & \makecell{t2i-prompts-3m~\cite{chen2025piflow}\\{\scriptsize (Official Prompt Upsampler)}} & \makecell{VidProM~\cite{wang2024vidprom}\\{\scriptsize (Upsampled By~\cite{huang2025selfforcing})}}
& \makecell{VidProM~\cite{wang2024vidprom}\\{\scriptsize (Upsampled By}\\{\scriptsize Gemini-3.5-Flash)}} & \makecell{OmniR2V~\cite{omnivbench2026}\\{\scriptsize (Upsampled By}\\{\scriptsize Gemini-3.5-Flash)}}\\
Resolution & $1024^2$ & $1024^2$ & $832\!\times\!480$
& $1344\!\times\!768$ & $1344\!\times\!768$\\
Frames & -- & -- & 81 & 124 & 124\\
FPS & -- & -- & 16 & 24 & 24\\
\midrule
\multicolumn{6}{c}{\textbf{Model and Optimization Settings}} \\
\midrule
Student LoRA rank & 256 & 256 & 256 & 256 & 256\\
Fake-score LoRA rank & 256 & 256 & 256 & 256 & 256\\
Velocity bases & 128 & 128 & 128 & 128 & 128\\
Queries & 2 & 2 & 2 & 2 & 2\\
Global batch size & 32 & 32 & 16 & 16 & 16\\
Optimizer & AdamW & AdamW & AdamW & AdamW & AdamW\\
Student learning rate & $5\!\times\!10^{-5}$ & $5\!\times\!10^{-5}$
& $5\!\times\!10^{-5}$ & $5\!\times\!10^{-5}$ & $5\!\times\!10^{-5}$\\
Fake-score learning rate & $5\!\times\!10^{-5}$ & $5\!\times\!10^{-5}$
& $5\!\times\!10^{-5}$ & $5\!\times\!10^{-5}$ & $5\!\times\!10^{-5}$\\
AdamW $\beta_1,\beta_2$ & $(0.9,0.95)$ & $(0.9,0.95)$ & $(0.9,0.95)$
& $(0.9,0.95)$ & $(0.9,0.95)$\\
Weight decay & 0 & 0 & 0 & 0 & 0\\
Training iterations & 3,000 & 3,000 & 1,000 & 1,000 & 1,000\\
EMA power & 0.1 & 0.1 & 0.1 & 0.1 & 0.1\\
GPUs & $16\!\times$GB200 & $16\!\times$GB200 & $16\!\times$GB200
& $16\!\times$GB200 & $16\!\times$GB200\\
\midrule
\multicolumn{6}{c}{\textbf{Distillation and Sampling Settings}} \\
\midrule
DM weight & 0.2 & 1.0 & 1.0 & 2.0 & 2.0\\
Fake-score warmup & 200 & 200 & 200 & 200 & 200\\
Student : fake updates & $1:1$ & $1:1$ & $1:1$ & $1:1$ & $1:1$\\
Teacher guidance & 1.0 & 4.0 & 5.0 & 1.0 & 1.0\\
Skip-layer guidance~\cite{hyung2025spatiotemporal} & -- & -- & [12] & -- & --\\
Timestep shift & 3.2 & 6.93 & 10 & $12\,/\,3$ & $12\,/\,3$\\
Final step size scale~\cite{chen2025piflow} & 1.0 & 1.0 & 0.3 & 0.5 & 0.6\\
Inference NFE & 4 & 4 & 4 & 4 & 4\\
\bottomrule
\end{tabular}}
\caption{\textbf{Experimental Configurations for Data-Free Diffusion Distillation.}}
\label{tab:supp_training_configuration}
\par
\endgroup
\end{table}

\begin{table}[tbp]
\begingroup
\centering
\footnotesize
\begin{tabular}{@{}lcccccc@{}}
\toprule
& \multicolumn{3}{c}{\textbf{Video World Models}}
& \multicolumn{3}{c}{\textbf{Streaming Generative Rendering}} \\
\cmidrule(lr){2-4}\cmidrule(lr){5-7}
\textbf{Stage} & \textbf{Stage 1} & \textbf{Stage 2} & \textbf{Stage 3}
& \textbf{Stage 1} & \textbf{Stage 2} & \textbf{Stage 3} \\
& \makecell{Causal\\Teacher} & \makecell{Student\\Initialization} & \makecell{Bidirectional\\Refinement}
& \makecell{Causal\\Teacher} & \makecell{Student\\Initialization} & \makecell{Bidirectional\\Refinement} \\
\midrule
\multicolumn{7}{c}{\textbf{Data Settings}} \\
\midrule
Training data & \multicolumn{3}{c}{SolarWM-Data~\cite{huang2026solarwm}} & Official LoRA~\cite{fang2026solarrenderer} & \multicolumn{2}{c}{SolarRenderer-Data~\cite{fang2026solarrenderer}} \\
Resolution & $1344\!\times\!768$ & $1344\!\times\!768$ & $1344\!\times\!768$ & -- & $1344\!\times\!768$ & $1344\!\times\!768$ \\
Frames & 124 & 124 & 124 & -- & 158 & 158 \\
FPS & 24 & 24 & 24 & -- & 24 & 24 \\
\midrule
\multicolumn{7}{c}{\textbf{Model and Optimization Settings}} \\
\midrule
LoRA rank & 384 & 384 & 384 & -- & 384 & 384 \\
Velocity bases & -- & 128 & 128 & -- & 128 & 128 \\
Queries & -- & 2 & -- & -- & 2 & -- \\
Global batch size & 16 & 16 & 16 & -- & 4 & 4 \\
Optimizer & AdamW & AdamW & AdamW & -- & AdamW & AdamW \\
Student learning rate & $5\!\times\!10^{-5}$ & $5\!\times\!10^{-5}$ & $2\!\times\!10^{-6}$ & -- & $5\!\times\!10^{-5}$ & $2\!\times\!10^{-6}$ \\
Fake-score learning rate & -- & $5\!\times\!10^{-5}$ & $4\!\times\!10^{-7}$ & -- & $5\!\times\!10^{-5}$ & $4\!\times\!10^{-7}$ \\
AdamW $\beta_1,\beta_2$ & $(0.9,0.95)$ & $(0.9,0.95)$ & $(0.9,0.95)$ & -- & $(0.9,0.95)$ & $(0.9,0.95)$ \\
Weight decay & 0 & 0 & 0 & -- & 0 & 0 \\
Training iterations & 1,500 & 1,000 & 800 & -- & 50 & 350 \\
EMA power & 0.1 & 0.1 & 0.1 & -- & 0.1 & 0.1 \\
GPUs & $16\!\times$GB200 & $16\!\times$GB200 & $16\!\times$GB200 & -- & $16\!\times$GB200 & $16\!\times$GB200 \\
\midrule
\multicolumn{7}{c}{\textbf{Distillation and Sampling Settings}} \\
\midrule
DM weight & -- & 2.0 & 2.0 & -- & 1.0 & 1.0 \\
Fake-score warmup & -- & 200 & -- & -- & -- & -- \\
Student : fake updates & -- & $1:1$ & $1:5$ & -- & $1:1$ & $1:5$ \\
Timestep shift & 12 & 12 & 12 & -- & 12 & 12 \\
Inference NFE & 32 & 4 & 4 & -- & 4 & 4 \\
\bottomrule
\end{tabular}
\caption{\textbf{Experimental Configurations for Autoregressive Video Diffusion Post-Training.}}
\label{tab:supp_world_model_configuration}
\label{tab:supp_solarrenderer_configuration}
\par
\endgroup
\end{table}

Although the continuous curvature head increases the student's
expressiveness, predicting within-step velocity variations places greater
demands on the features encoded by a single backbone evaluation. In practice,
velocity regression alone does not necessarily benefit from this added
flexibility. As shown in Table~\ref{tab:motivation}, replacing the linear head
with a curvature head increases MMD$^2$ from 10.46 to 12.82, rather than
improving intermediate-state distribution alignment.
This behavior arises because velocity regression adjusts student state
distributions only indirectly through velocity updates, so imperfect fitting can leave student
queries outside the teacher distribution, where teacher feedback may be less
reliable (Figure~\ref{fig:curvature_head_and_dtr}(b)).

Unlike pure velocity regression, distributional trajectory regression aims to
directly align intermediate query-state distributions with the teacher
distribution and reduce off-distribution queries. To accomplish this, we apply
distribution matching to student query states while retaining velocity
regression at the same locations (Figure~\ref{fig:curvature_head_and_dtr}(c)),
with the joint objective
\par
\begingroup
\vspace{-8pt}
\fontsize{8pt}{10pt}\selectfont
\setlength{\abovedisplayskip}{0pt}
\setlength{\abovedisplayshortskip}{0pt}
\begin{equation}
    \mathcal L_{\mathrm{DTR}}
    =\mathcal L_{\mathrm{VR}}
    +\lambda_{\mathrm{DM}}\mathcal L_{\mathrm{DM}},
\label{eq:dtm_student_objective}
\end{equation}
\par
\endgroup
\begin{figure*}[!tb]
    \centering
    \includegraphics[width=\linewidth]{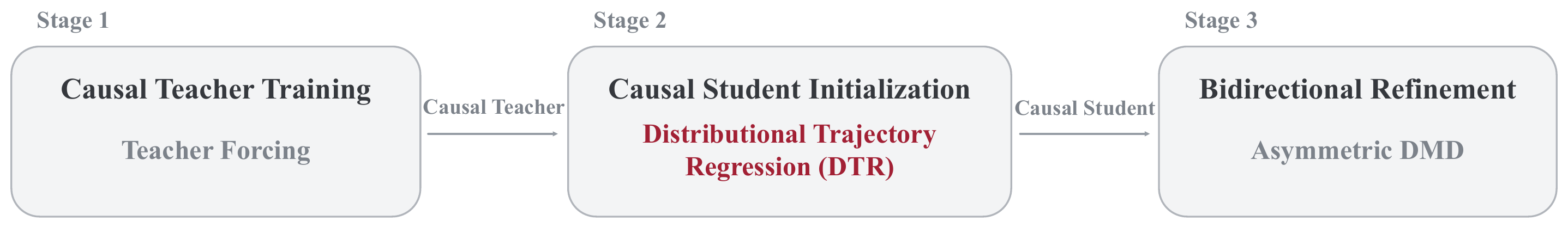}
    \caption{\textbf{Autoregressive Post-Training Pipeline of AnyFlow 2.0.}
    Following Causal Forcing~\cite{zhu2026causalforcing}, we adopt a three-stage
    post-training pipeline. The key difference is in the second stage, where
    DTR replaces ODE initialization, using the same data as causal teacher
    training instead of teacher-generated ODE pairs.}
    \label{fig:causal_post_training}
\end{figure*}

\noindent
where \(\lambda_{\mathrm{DM}}\) balances the two terms. The velocity
regression loss is defined as
\par
\begingroup
\vspace{-8pt}
\fontsize{8pt}{10pt}\selectfont
\setlength{\abovedisplayskip}{0pt}
\setlength{\abovedisplayshortskip}{0pt}
\begin{equation}
    \mathcal L_{\mathrm{VR}}
    =\mathbb E\!\left[
        \left\|v_\theta(q)-
        v_\phi\!\left(\operatorname{sg}[x_\theta(q)],q,c\right)
        \right\|_2^2
    \right],
\label{eq:dtm_velocity}
\end{equation}
\par
\endgroup
\noindent

where \(\phi\) denotes the frozen teacher, \(\operatorname{sg}\) denotes
stop-gradient. The teacher-query state is detached, so this term updates the student through
\(v_\theta(q)\), as shown in Figure~\ref{fig:curvature_head_and_dtr}(b).
The distribution-matching term directly updates student query states using
the teacher--student score difference~\cite{yin2024one,yin2024improved}.
Let \(\widetilde x_u\) be a re-noised sample derived from \(x_\theta(q)\)
at score-evaluation time \(u\). Using the frozen teacher score \(s_\phi\)
and an auxiliary fake score \(s_\psi\), the distributional update is
\par
\begingroup
\vspace{-8pt}
\fontsize{8pt}{10pt}\selectfont
\setlength{\abovedisplayskip}{0pt}
\setlength{\abovedisplayshortskip}{0pt}
\begin{equation}
    \nabla_\theta\mathcal L_{\mathrm{DM}}
    =\mathbb E\!\left[
        w_{\mathrm{DM}}
        \left(\frac{\partial\widetilde x_u}{\partial\theta}\right)^{\!\top}
        \operatorname{sg}\!\left[
            s_\psi(\widetilde x_u,u)-s_\phi(\widetilde x_u,u)
        \right]
    \right],
\label{eq:dtm_distribution_gradient}
\end{equation}
\par
\endgroup
\noindent

where \(w_{\mathrm{DM}}\) weights the score difference and conditioning
arguments are omitted for clarity. Unlike the detached teacher-query branch,
this term retains gradients through the student query state
\(x_\theta(q)\), as shown in Figure~\ref{fig:curvature_head_and_dtr}(c).

\myPara{Choice of Trajectory Supervision in Joint Distillation.}
For joint trajectory and distribution distillation, AnyFlow 2.0 uses velocity
regression for trajectory supervision. We also study alternative trajectory
objectives to examine how they interact with distribution matching.
As shown in Table~\ref{tab:dm_design_ablation}, distribution matching alone leads
to a substantial loss of sample diversity, while adding trajectory supervision
helps mitigate mode collapse. However, the MeanFlow objective supervises
data-derived states, whereas distribution matching operates on student-generated
states. This misalignment can require substantial distributional correction,
resulting in suboptimal diversity. In contrast, teacher rollout starts from
intermediate student states and integrates the teacher ODE to construct endpoint
targets~\cite{wu2026diversity,liu2026crossdistill}. Although this supervision
preserves diversity, it does not provide fine-grained corrections along the
student's trajectory, leading to lower visual quality in our comparison.
Velocity regression instead provides fine-grained directional guidance at the
same intermediate student states used for distribution matching, allowing the
two objectives to complement each other and better balance visual quality and
sample diversity.

\subsubsection{Parameterized Fake Score}
\label{sec:parameterized_fake_score}

In DTR, distribution matching corrects state-distribution errors that remain
after velocity regression, requiring accurate fake-score estimates at the
student's intermediate states. However, standard fake-score estimation in DMD
faces two challenges in this setting: extrapolation errors and distribution
mixing. As illustrated in Figure~\ref{fig:dense_tm_comparison}(a), first,
extrapolating intermediate student states to the clean endpoint
using predicted velocities ignores corrections from later student steps.
Full-range re-noising can propagate these errors into distributional supervision.
Second, clean estimates extrapolated from different student steps and query times
induce distinct distributions, which standard fake-score learning mixes without
distinguishing their sources, compromising query-specific score estimates.

\begin{table*}[!tb]
\centering
\begin{tabular}{l c c|c c c}
\toprule
\textbf{Model} & \textbf{Params} & \textbf{NFEs}
& \textbf{GenEval $\uparrow$} & \textbf{DPG-Bench $\uparrow$}
& \textbf{OneIG-EN $\uparrow$} \\
\midrule
FLUX.1-Dev~\cite{bfl2024flux1} & 12B & 32 & 65.69 & 84.03 & 43.73 \\
\midrule
$\pi$-Flow~\cite{chen2025piflow} & \multirow{3}{*}{12B} &  & 69.18 & 84.26 & 41.15 \\
SMD~\cite{zhang2026simplifying} & &  & 70.93 & 84.80 & 42.09 \\
\rowcolor{mitblue}AnyFlow 2.0 & & \multirow{-3}{*}{4} & \textbf{71.06} & \textbf{84.81} & \textbf{42.51} \\
\midrule
\midrule
FLUX.3 Image Klein-base~\cite{bfl2026flux3image} & 5.6B & 32$\times2$ & 89.46 & 87.60 & 56.46 \\
\midrule
NoiseToNova Turbo PDD~\cite{noisetonova2026flux3pdd} & &  & \textbf{89.95} & 87.35 & 55.94 \\
\rowcolor{mitblue}AnyFlow 2.0 & \multirow{-2}{*}{5.6B} & \multirow{-2}{*}{4} & 88.39 & \textbf{87.52} & \textbf{56.23} \\
\bottomrule
\end{tabular}
\caption{\textbf{Text-to-Image Diffusion Distillation Evaluation.}
All models are evaluated at $1024\times1024$ resolution.}
\label{tab:t2i_comparison}
\end{table*}

\input{figures/flux3_image_comparison}

To tackle these two problems, we introduce a \emph{parameterized fake score}
with local re-noising, as illustrated in Figure~\ref{fig:dense_tm_comparison}(b). For each
intermediate query $q$, we form a clean reference
\(\hat x_0^{t,q}=x_\theta(q)-q\bar v_\theta(t,q)\), where
\(\bar v_\theta(t,q)=[x_\theta(q)-x_t]/(q-t)\), and re-noise it using
Gaussian noise \(\epsilon\sim\mathcal N(0,I)\) to obtain
\(\widetilde x_u=(1-u)\hat x_0^{t,q}+u\epsilon\).
We restrict the re-noising time to $u\in(r,t)$, the noise range of the enclosing
student step, to limit the influence of extrapolation errors. Using the
continuous curvature head described in Sec.~\ref{sec:architecture}, the
score-evaluation time $u$ conditions the backbone feature encoding, while the
source extrapolation range $(t,q)$ controls the head readout, allowing the fake
model to distinguish query-dependent distributions.
The fake model is trained by velocity regression:
\par
\begingroup
\vspace{-8pt}
\fontsize{8pt}{10pt}\selectfont
\setlength{\abovedisplayskip}{0pt}
\setlength{\abovedisplayshortskip}{0pt}
\begin{equation}
    \mathcal L_{\mathrm{fake}}
    =\mathbb E\!\left[
        \left\|v_\psi^{\mathrm{fake}}\!\left(
            \operatorname{sg}[\widetilde x_u],u;t,q,c
        \right)-\left(\epsilon-\operatorname{sg}[\hat x_0^{t,q}]\right)
        \right\|_2^2
    \right].
\label{eq:dtm_fake_score}
\end{equation}
\par
\endgroup

As shown in Table~\ref{tab:fake_score_comparison}, restricting standard fake-score
learning to local re-noising improves VBench Overall from 84.13 to 84.63,
supporting the benefit of local re-noising in mitigating extrapolation errors. Adding source conditioning through the
parameterized fake score further improves VBench Overall to 85.02, supporting
the effectiveness of the parameterized fake-score design. These improvements in visual quality are achieved without a substantial loss
of sample diversity. Together, these results show that the parameterized fake score and local
re-noising provide complementary improvements in generation quality.

\input{figures/teaser_h3_wan14b}

\subsection{AnyFlow 2.0 Applications}
\label{sec:applications}

\myPara{Data-Free Distillation for Bidirectional Diffusion Models.}
We apply DTR to bidirectional diffusion models for text-to-image generation
(FLUX.1-Dev-12B~\cite{bfl2024flux1} and FLUX.3-Base-5.6B~\cite{bfl2026flux3image}),
text-to-video generation (Wan2.1-T2V-14B~\cite{wan2025}), and omnimodal generation
(H3-T2VA-33B and H3-Ref2VA-33B~\cite{minimax2026h3}). Training uses task-specific
conditioning inputs, including text and reference inputs where applicable,
without using ground-truth target media or a precomputed teacher-trajectory dataset.

\myPara{Data-Driven Trajectory Initialization for Causal Diffusion Models.}
We apply DTR to autoregressive video diffusion post-training, focusing on
video world models and streaming generative rendering. Following the three-stage
Causal Forcing pipeline~\cite{zhu2026causalforcing}, we replace causal ODE
initialization in Stage 2 with DTR (Figure~\ref{fig:causal_post_training}). For video
world models, we follow SolarWM-H3~\cite{huang2026solarwm} and replace its
AnyFlow~\cite{gu2026anyflow} trajectory initialization with DTR. For streaming
generative rendering, we follow SolarRenderer-H3~\cite{fang2026solarrenderer} and
adopt the same dataset and training recipe, replacing its trajectory
initialization with DTR. All other training stages and recipes remain unchanged
for a fair comparison.

\section{Experiments}

\subsection{Implementation Details}

We experiment with AnyFlow 2.0 for data-free bidirectional diffusion distillation
and trajectory initialization for autoregressive video diffusion post-training.
Experiments are conducted on 16 NVIDIA GB200 GPUs, primarily evaluating
4-NFE generation. We
re-evaluate baselines and our models using shared initial noise and conditioning
inputs. Detailed training configurations are provided in
Tables~\ref{tab:supp_training_configuration} and~\ref{tab:supp_world_model_configuration}.
For ablation studies, we use the same training configurations and report the
final checkpoints, whereas for comparisons with prior methods, we select checkpoints
through visual inspection, which may differ from those favored by benchmark
scores.

\begin{table*}[!tb]
\centering
\resizebox{\linewidth}{!}{\begin{tabular}{l c c c| c c c| c c| c c}
\toprule
\multirow{3}{*}{\textbf{Model}} & \multirow{3}{*}{\textbf{Params}} & \multirow{3}{*}{\textbf{Data-Free}} & \multirow{3}{*}{\textbf{NFEs}} & \multicolumn{3}{c|}{\textbf{VBench Score}} & \multicolumn{4}{c}{\textbf{Diversity Score}} \\
\cmidrule(lr){5-7}\cmidrule(lr){8-11}
& & & & \multirow{2}{*}{\textbf{Quality $\uparrow$}} & \multirow{2}{*}{\textbf{Semantic $\uparrow$}} & \multirow{2}{*}{\textbf{Overall $\uparrow$}} & \multicolumn{2}{c|}{\textbf{V-JEPA 2}} & \multicolumn{2}{c}{\textbf{VideoMAEv2}} \\
\cmidrule(lr){8-9}\cmidrule(lr){10-11}
& & & & & & & \textbf{Cosine $\uparrow$} & \textbf{L2 $\uparrow$} & \textbf{Cosine $\uparrow$} & \textbf{L2 $\uparrow$} \\
\midrule
Wan2.1-T2V-14B~\cite{wan2025} & 14B & -- & 50$\times2$ & 84.38 & 80.39 & 83.58 & 0.1409 & 29.03 & 0.0286 & 3.95 \\
\midrule
rCM~\cite{zheng2025large} & & \xmark & \multirow{5}{*}{4} & 85.61 & 81.60 & 84.81 & 0.0922 & 22.65 & 0.0156 & 2.81 \\
AnyFlow~\cite{gu2026anyflow} & & \xmark & & 85.76 & \textbf{82.25} & \textbf{85.06} & 0.0910 & 22.55 & 0.0140 & 2.68 \\
PDD~\cite{shaul2026parallel} & & \cmark & & 85.84 & 80.29 & 84.73 & 0.0978 & 23.71 & 0.0139 & 2.77 \\
SMD~\cite{zhang2026simplifying} & & \cmark & & 85.84 & 80.83 & 84.84 & 0.0774 & 20.71 & 0.0156 & 2.91 \\
\rowcolor{mitblue}AnyFlow 2.0 & \multirow{-5}{*}{14B} & \cmark & & \textbf{85.94} & 81.34 & 85.02 & \textbf{0.1119} & \textbf{25.41} & \textbf{0.0211} & \textbf{3.36} \\
\bottomrule
\end{tabular}}
\caption{\textbf{Text-to-Video Diffusion Distillation Evaluation.}
We use the extended VBench prompts released by Self-Forcing~\cite{huang2025selfforcing}
for evaluation at $480\times832$ resolution.}
\label{tab:t2v_comparison}
\end{table*}

\begin{table*}[!tb]
\centering
\begin{subtable}[t]{\linewidth}
  \centering
  \resizebox{\linewidth}{!}{%
    \begin{tabular}{l c c c c c c c c c}
     \toprule
    \multirow{2}{*}{\textbf{Model}}
    & \multirow{2}{*}{\textbf{NFEs}}
    & \multicolumn{3}{c}{\textbf{Video Quality}}
    & \multicolumn{2}{c}{\textbf{Audio Quality}}
    & \multicolumn{3}{c}{\textbf{Audio-Video Alignment}} \\
    \cmidrule(lr){3-5}
    \cmidrule(lr){6-7}
    \cmidrule(lr){8-10}
    & &
    \textbf{\shortstack{Quality $\uparrow$}}
    & \textbf{\shortstack{Semantic $\uparrow$}}
    & \textbf{\shortstack{Overall $\uparrow$}}
    & \textbf{\shortstack{Aesthetics $\uparrow$}}
    & \textbf{\shortstack{IB-TA $\uparrow$}}
    & \textbf{\shortstack{IB-AV $\uparrow$}}
    & \textbf{\shortstack{DeSync $\downarrow$}}
    & \textbf{\shortstack{JavisScore $\uparrow$}} \\
    \midrule

    H3-T2VA-33B~\cite{minimax2026h3} & 32
    & 85.40 & 83.12 & 84.95 & 3.5153 & 0.1422 & 0.2268 & 0.7532 & 0.1871 \\
    \midrule
    PDMD~\cite{wang2026pdmd} & \multirow{4}{*}{4}
    & \textbf{86.50} & 82.59 & \textbf{85.72} & 3.4540 & 0.1333 & 0.1916 & 0.7780 & 0.1542 \\
    SMD~\cite{zhang2026simplifying} &
    & 86.21 & 82.06 & 85.38 & 3.4537 & 0.1489 & \textbf{0.2429} & 0.7711 & 0.1974 \\
    PTD~\cite{feng2026parametric} &
    & 85.93 & 82.44 & 85.23 & 3.4529 & 0.1401 & 0.2318 & \textbf{0.7261} & 0.1913 \\
    \rowcolor{mitblue}AnyFlow 2.0 &
    & 85.98 & \textbf{83.36} & 85.45 & \textbf{3.4563} & \textbf{0.1509} & 0.2427 & 0.7354 & \textbf{0.1980} \\

    \bottomrule
    \end{tabular}%
  }
  \caption{Evaluation on H3-T2VA-33B. We report
  VBench~\cite{huang2024vbench} for visual quality,
  Audiobox Aesthetics~\cite{tjandra2025audiobox} for audio quality,
  ImageBind similarities~\cite{girdhar2023imagebind} for text--audio
  and audio--video alignment, and DeSync~\cite{iashin2024synchformer,cheng2025mmaudio}
  and JavisScore~\cite{liu2026javisdit} for audio--video synchronization.}
\end{subtable}
\par\vspace{8pt}

\begin{subtable}[t]{\linewidth}
  \centering
  \resizebox{\linewidth}{!}{%
  \begin{tabular}{l c|c c c c|c}
  \toprule
  \textbf{Model} & \textbf{NFEs}
  & \makecell{\textbf{Reference}\\\textbf{Fidelity (RF) $\uparrow$}}
  & \makecell{\textbf{Instruction}\\\textbf{Realization (IR) $\uparrow$}}
  & \makecell{\textbf{Video Quality}\\\textbf{(VQ) $\uparrow$}}
  & \textbf{Overall $\uparrow$} & \textbf{T-DINO $\uparrow$} \\
  \midrule
  H3-Ref2VA-33B~\cite{minimax2026h3} & 32
  & 62.79 & 92.10 & 42.97 & 65.95 & 1.0000 \\
  \midrule
  SMD~\cite{zhang2026simplifying} &
  & 62.39 & 91.62 & \textbf{43.20} & 65.74 & 0.8204 \\
  \rowcolor{mitblue}AnyFlow 2.0 & \multirow{-2}{*}{4}
  & \textbf{62.62} & \textbf{92.24} & 42.85 & \textbf{65.90} & \textbf{0.8448} \\
  \bottomrule
  \end{tabular}%
  }
  \caption{Evaluation on H3-Ref2VA-33B. We report
  OmniVBench~\cite{omnivbench2026} for reference fidelity, instruction
  realization, and video quality. We additionally measure DINOv2~\cite{oquab2023dinov2} feature
  similarity between generated videos and the 32-NFE teacher
  outputs, denoted as T-DINO.}
\end{subtable}
\caption{\textbf{Omnimodal Diffusion Distillation Evaluation.}
All distilled models use 4 NFEs and are evaluated at $768\times1344$ resolution.}
\label{tab:omni_comparison}
\end{table*}

\subsection{Main Results}

\subsubsection{Text-to-Image Diffusion Distillation}

\myPara{Experiment Setting.}
We use the image prompts released by $\pi$-Flow~\cite{chen2025piflow}
to train FLUX.1-Dev~\cite{bfl2024flux1} and
FLUX.3-Base~\cite{bfl2026flux3image}. We evaluate on
the English split of OneIG-Bench~\cite{chang2025oneig}, DPG-Bench~\cite{hu2024ella},
and GenEval~\cite{ghosh2023geneval}. All models are evaluated at
$1024\times1024$ resolution.
Our baselines include the data-free
methods $\pi$-Flow~\cite{chen2025piflow}, SMD~\cite{zhang2026simplifying},
and PDD~\cite{shaul2026parallel}, all of which use velocity-regression
supervision. For SMD and $\pi$-Flow, we use their officially released
checkpoints. For PDD on FLUX.3, we use a third-party
checkpoint~\cite{noisetonova2026flux3pdd}.

\myPara{Quantitative Comparison.}
As shown in Table~\ref{tab:t2i_comparison}, AnyFlow 2.0 ranks first among the
compared distilled models on all reported metrics for FLUX.1-Dev. On FLUX.3,
it outperforms PDD on DPG-Bench and OneIG-EN while scoring slightly lower
on GenEval. With only 4 NFEs, its OneIG-EN score nearly matches the 32-step
teacher (56.23 vs.\ 56.46).

\myPara{Qualitative Comparison.}
As shown in Figure~\ref{fig:flux3_image_comparison}, we compare PDD and
AnyFlow 2.0 at 4 sampling steps with the 32-step FLUX.3 teacher. Both methods
largely preserve the teacher's composition, but PDD exhibits local structural
artifacts in the highlighted regions. AnyFlow 2.0 better corrects these local
artifacts through joint trajectory and distribution supervision.

\subsubsection{Text-to-Video Diffusion Distillation}

\myPara{Experiment Setting.}
We train Wan2.1-T2V-14B~\cite{wan2025} on the
VidProM~\cite{wang2024vidprom} prompts released by
Self-Forcing~\cite{huang2025selfforcing}. Following PDD~\cite{shaul2026parallel},
we evaluate quality with VBench~\cite{huang2024vbench} and within-prompt
diversity with V-JEPA 2~\cite{assran2025vjepa2} and
VideoMAEv2~\cite{wang2023videomaev2} cosine and L2 distances.
We compare against rCM~\cite{zheng2025large} and AnyFlow~\cite{gu2026anyflow},
which require synthetic training data, and the data-free velocity-regression
methods PDD~\cite{shaul2026parallel} and SMD~\cite{zhang2026simplifying}.

\myPara{Quantitative Comparison.}
As shown in Table~\ref{tab:t2v_comparison}, compared with rCM and AnyFlow,
both joint trajectory and distribution
distillation methods, AnyFlow 2.0 maintains comparable generation quality
while achieving markedly higher diversity, with a V-JEPA 2 L2 score of
25.41 versus 22.65 and 22.55, respectively. Compared with PDD and SMD, AnyFlow 2.0 achieves both higher visual quality
and greater sample diversity, demonstrating the effectiveness of joint
trajectory and distribution supervision.

\myPara{Qualitative Comparison.}
As shown in Figure~\ref{fig:combined_teaser}, AnyFlow 2.0 maintains visual quality
comparable to AnyFlow while exhibiting greater diversity in robot poses,
backgrounds, and motion patterns across random seeds.
PDD~\cite{shaul2026parallel} also produces diverse robot appearances and poses,
but some samples exhibit softer body details and background textures than
AnyFlow 2.0.
Some SMD~\cite{zhang2026simplifying} samples exhibit grayish outputs, while
AnyFlow 2.0 produces more natural colors and finer visual details. These comparisons support the complementary roles of trajectory
and distribution supervision in preserving diversity and improving visual details.

\input{figures/h3_t2va_comparison}
\input{figures/ref2va_comparison}

\subsubsection{Omnimodal Diffusion Distillation}

\myPara{Experiment Setting.}
For H3-T2VA~\cite{minimax2026h3}, we use Gemini-3.5-Flash to rewrite the
VidProM~\cite{wang2024vidprom} prompts released by
Self-Forcing~\cite{huang2025selfforcing} to match H3's caption style.
We evaluate video quality, audio quality, and audio--video alignment using
the metrics in Table~\ref{tab:omni_comparison}(a). Our baselines are
PDMD~\cite{wang2026pdmd}, which uses pure distribution matching, and
SMD~\cite{zhang2026simplifying} and PTD~\cite{feng2026parametric}, which use
pure velocity regression.
For H3-Ref2VA, we use the training set and evaluation protocol released with
OmniVBench~\cite{omnivbench2026} and compare against SMD~\cite{zhang2026simplifying}.

\myPara{Quantitative Comparison.}
As shown in Table~\ref{tab:omni_comparison}(a), on H3-T2VA, AnyFlow 2.0 achieves
higher VBench Overall than the pure velocity-regression baselines SMD and PTD.
Compared with PDMD, it delivers better audio quality and substantially stronger
audio--video alignment.
On H3-Ref2VA (Table~\ref{tab:omni_comparison}(b)), AnyFlow 2.0 nearly matches
the 32-NFE teacher's reference fidelity (62.62 vs.\ 62.79) while outperforming
SMD in Overall score.

\myPara{Qualitative Comparison.}
As shown in Figure~\ref{fig:h3_t2va_comparison}, on H3-T2VA, AnyFlow 2.0 preserves
finer high-frequency visual details than PDMD, such as the foliage and branches
in the jeep example. Compared with the pure velocity-regression baseline SMD,
it also produces more stable structures, as illustrated by the dog's body shape.
On H3-Ref2VA, Figure~\ref{fig:ref2va_comparison} shows that AnyFlow 2.0 better follows
the reference camera motion and reduces structural artifacts in the sword in
the fencing example.

\begin{table*}[!tb]
\centering
\resizebox{\linewidth}{!}{%
\begin{tabular}{l c c|c c c|c c c c c c|c}
\toprule
\multirow{2}{*}{\textbf{Method}}
& \multirow{2}{*}{\textbf{Stage}}
& \multirow{2}{*}{\textbf{NFEs}}
& \multicolumn{3}{c|}{\textbf{\makecell{SANA-WM\\Pose Acc. $\downarrow$}}}
& \multicolumn{7}{c}{\textbf{Orbia $\uparrow$}} \\
\cmidrule(lr){4-6}\cmidrule(lr){7-13}
& & & \textbf{R} & \textbf{T} & \textbf{CMC}
& \textbf{Control} & \textbf{Quality}
& \textbf{\makecell{Input\\Preservation}} & \textbf{Persistence}
& \textbf{\makecell{3D\\Consistency}} & \textbf{Stability}
& \textbf{Overall} \\
\midrule
SolarWM-H3~\cite{huang2026solarwm} & Bidirectional Teacher & 32 & 12.65 & 1.65 & 1.75 & 68.71 & 69.87 & 67.67 & 57.06 & 61.23 & 75.45 & 68.33 \\
Causal-SolarWM-H3 & Causal Teacher & 32 & 11.29 & 1.74 & 1.81 & 62.07 & 68.71 & 67.32 & 58.80 & 66.28 & 71.82 & 66.30 \\
\midrule
Causal Forcing~\cite{zhu2026causalforcing} & \multirow{3}{*}{Causal Student Init} & \multirow{3}{*}{4} & 14.37 & 1.86 & 1.96 & 57.31 & 64.37 & 66.67 & 55.24 & 64.51 & 68.46 & 62.75 \\
AnyFlow~\cite{gu2026anyflow} & & & 13.84 & 1.83 & 1.93 & 58.68 & 63.12 & 66.12 & \textbf{58.86} & \textbf{70.55} & 67.75 & 63.55 \\
\rowcolor{mitblue}AnyFlow 2.0 & & & \textbf{12.86} & \textbf{1.78} & \textbf{1.86} & \textbf{61.83} & \textbf{66.62} & \textbf{67.25} & 58.76 & 67.75 & \textbf{71.43} & \textbf{65.77} \\
\midrule
Causal Forcing~\cite{zhu2026causalforcing} & \multirow{3}{*}{Bidirectional Refinement} & \multirow{3}{*}{4} & 9.28 & 1.46 & 1.52 & 79.20 & 76.04 & 66.02 & 60.29 & 63.12 & 82.74 & 74.30 \\
AnyFlow~\cite{gu2026anyflow} & & & 10.53 & 1.59 & 1.65 & 76.29 & 73.97 & 66.60 & 60.27 & 61.92 & 79.85 & 72.41 \\
\rowcolor{mitblue}AnyFlow 2.0 & & & \textbf{5.51} & \textbf{1.33} & \textbf{1.37} & \textbf{82.00} & \textbf{76.23} & \textbf{68.30} & \textbf{65.15} & \textbf{65.16} & \textbf{84.76} & \textbf{76.37} \\
\bottomrule
\end{tabular}%
}
\caption{\textbf{Video World Model Evaluation.}
All students are evaluated at 4 NFEs and $768\times1344$ resolution, with 32-NFE bidirectional and causal teachers included for reference.
We report evaluation metrics provided by SANA-WM~\cite{zhu2026sanawm} and Orbia~\cite{lu2026orbia}.}
\label{tab:world_model_comparison}
\end{table*}

\input{figures/world_model_visualization}

\subsubsection{Video World Models}

\myPara{Experiment Setting.}
We post-train SolarWM-H3~\cite{huang2026solarwm} for autoregressive video world
modeling and compare with Causal Forcing~\cite{zhu2026causalforcing} and
AnyFlow~\cite{gu2026anyflow} under the same training setup. We evaluate at
4 NFEs using the SANA-WM~\cite{zhu2026sanawm} and Orbia~\cite{lu2026orbia}
metrics. Detailed training configurations are provided in
Table~\ref{tab:supp_world_model_configuration}.

\myPara{Quantitative Comparison.}
As shown in Table~\ref{tab:world_model_comparison}, AnyFlow 2.0 consistently improves causal student initialization over Causal Forcing and AnyFlow, achieving an Orbia Overall score of 65.77 versus 62.75 and 63.55, respectively. These gains carry through subsequent bidirectional refinement.

\myPara{Qualitative Comparison.}
As shown in Figure~\ref{fig:world_model_visualization}, AnyFlow 2.0 better preserves
the recorded camera motion and scene layout than Causal Forcing and AnyFlow.
As the rollout progresses, the baselines deviate from the reference viewpoint,
producing views inconsistent with the prescribed camera path. In contrast,
AnyFlow 2.0 follows the camera motion more closely and maintains more consistent
spatial relationships between foreground objects and background structures.

\begin{table*}[t]
\centering
\resizebox{\linewidth}{!}{%
\begin{tabular}{l c c|c c c c|c c c c}
\toprule
\multirow{3}{*}{\textbf{Method}}
& \multirow{3}{*}{\textbf{Type}}
& \multirow{3}{*}{\textbf{NFEs}}
& \multicolumn{4}{c|}{\textbf{Gemini Elo}}
& \multicolumn{4}{c}{\textbf{Automatic Score}} \\
\cmidrule(lr){4-7}\cmidrule(lr){8-11}
& & & \multirow{2}{*}{\textbf{Overall}}
& \multirow{2}{*}{\textbf{Quality}}
& \multirow{2}{*}{\textbf{Structure}} & \textbf{First}
& \multirow{2}{*}{\textbf{Overall}}
& \multirow{2}{*}{\textbf{Quality}}
& \multirow{2}{*}{\textbf{Structure}} & \textbf{First} \\
& & & & & & \textbf{Frame} & & & & \textbf{Frame} \\
\midrule
SolarRenderer~\cite{fang2026solarrenderer} & Bidirectional & 50 & 1382 & 1341 & 1228 & 1419 & 71.6 & 69.3 & 57.8 & 68.8 \\
\midrule
LynnReal-Omni~\cite{mao2026lynnreal} & Bidirectional & 4 & 1396 & 1373 & 1214 & 1392 & 70.0 & 70.7 & 55.4 & 67.5 \\
SolarRenderer~\cite{fang2026solarrenderer} & Bidirectional & 4 & 1413 & 1395 & 1303 & 1423 & 71.6 & 69.1 & 61.0 & 66.7 \\
\midrule
SolarRenderer~\cite{fang2026solarrenderer} & Causal & 4 & 1312 & 1278 & 1249 & 1337 & 71.0 & 68.5 & 59.2 & 65.7 \\
\rowcolor{mitblue}AnyFlow 2.0 & Causal & 4 & \textbf{1404} & \textbf{1365} & \textbf{1266} & \textbf{1450} & \textbf{72.0} & \textbf{69.1} & \textbf{59.9} & \textbf{68.3} \\
\bottomrule
\end{tabular}%
}
\caption{\textbf{Streaming Generative Rendering Evaluation.}
We report Gemini Elo ratings and automatic scores on the generalization split provided with SolarRenderer.}
\label{tab:solarrenderer_comparison}
\end{table*}

\subsubsection{Streaming Generative Rendering}

\myPara{Experiment Setting.}
We apply AnyFlow 2.0 to post-train SolarRenderer~\cite{fang2026solarrenderer}
for streaming generative rendering. We retain the causal teacher, bidirectional
teacher, and refinement recipe of SolarRenderer-Causal, replacing its student
initialization with DTR from a zero-initialized LoRA. Following SolarRenderer's
protocol, we evaluate on its generalization benchmark using Gemini 3.8
Flash~\cite{google2026gemini38flash} Elo ratings and automatic scores
(Table~\ref{tab:solarrenderer_comparison}). Detailed training configurations are
provided in Table~\ref{tab:supp_solarrenderer_configuration}.

\myPara{Quantitative Comparison.}
As shown in Table~\ref{tab:solarrenderer_comparison}, AnyFlow 2.0 outperforms
causal SolarRenderer across all reported Gemini Elo and automatic metrics,
raising Overall Elo from 1312 to 1404. Its Overall Elo approaches that of the
4-NFE bidirectional SolarRenderer and exceeds those of the 50-NFE bidirectional
model and LynnReal-Omni~\cite{mao2026lynnreal}. These results highlight the benefit
of DTR as a causal student initialization for subsequent distributional refinement.

\input{figures/streaming_generative_rendering_comparison}

\section{Conclusion}

We introduce AnyFlow 2.0, a single-stage diffusion distillation framework that unifies trajectory and distribution supervision through distributional trajectory regression (DTR). Built on a continuous curvature head, DTR jointly supervises intermediate state distributions and their corresponding velocities along the student's own trajectory, enabling the two objectives to complement each other under limited sampling budgets. Across image, video, and omnimodal diffusion models, AnyFlow 2.0 achieves competitive data-free distillation results, with higher video diversity and improved audio--video alignment over the compared distilled baselines. It also provides effective causal student initialization for video world modeling and streaming generative rendering, with gains that persist through subsequent bidirectional refinement. These results highlight the potential of aligned, fine-grained joint supervision for scalable few-step diffusion distillation.

\myPara{Limitations and Future Work.}
DTR incurs higher training costs than pure velocity regression due to
online training of an auxiliary fake-score model. Besides, our experiments primarily
evaluate 4-NFE generation, and we have not systematically studied quality,
diversity, and trajectory preservation at more restrictive budgets of
1--2 NFEs.
One interesting direction for future work is to investigate trajectory
representations and better training recipes for preserving generation
quality and diversity at 1--2 NFEs.

{
  \small
  \bibliographystyle{unsrt}
  \bibliography{arxiv}
}

\end{document}